\pdfoutput=1
\RequirePackage[OT1]{fontenc}
\documentclass[letterpaper,10pt,conference]{ieeeconf}

\IEEEoverridecommandlockouts
\usepackage{graphicx}
\usepackage{amsmath,amssymb}
\usepackage{algorithm}
\usepackage{algpseudocode}
\usepackage{booktabs}
\usepackage{multirow}
\usepackage{afterpage}
\usepackage{cite}
\usepackage{url}

\title{FRAME: Fact-Grounded Reasoning and Arbitration for Multiple Embodied Agents on Edge Devices}

\author{Yaxuan Wang$^{1,\dagger}$, Zeming Li$^{2,\dagger}$, Ruizi Yu$^{3}$, Yaoming Li$^{2}$, Yangyujia Wang$^{4}$,\\
BoWen Ye$^{2}$, Ruiqi Ma$^{5}$, Wenming Zhou$^{6}$, and Tong Yang$^{2,*}$%
\thanks{\raggedright$^{1}$Yuanpei College, Peking University}%
\thanks{\raggedright$^{2}$School of Computer Science, Peking University}%
\thanks{\raggedright$^{3}$School of Software \& Microelectronics, Peking University}%
\thanks{\raggedright$^{4}$School of Mathematical Sciences, Peking University}%
\thanks{\raggedright$^{5}$School of Information and Communication Engineering,
Beijing University of Posts and Telecommunications}%
\thanks{\raggedright$^{6}$Beijing Jinruyi Large Model Technology Co., Ltd.}%
\thanks{\raggedright$^{*}$Corresponding author: Tong Yang. Email: yangtong@pku.edu.cn.}%
\thanks{\raggedright$^{\dagger}$These authors contributed equally to this work.}%
}

\begin{document}

\maketitle
\thispagestyle{empty}
\pagestyle{empty}

\suppressfloats[t]
\begin{figure}[t]
\centering
\includegraphics[width=\columnwidth]{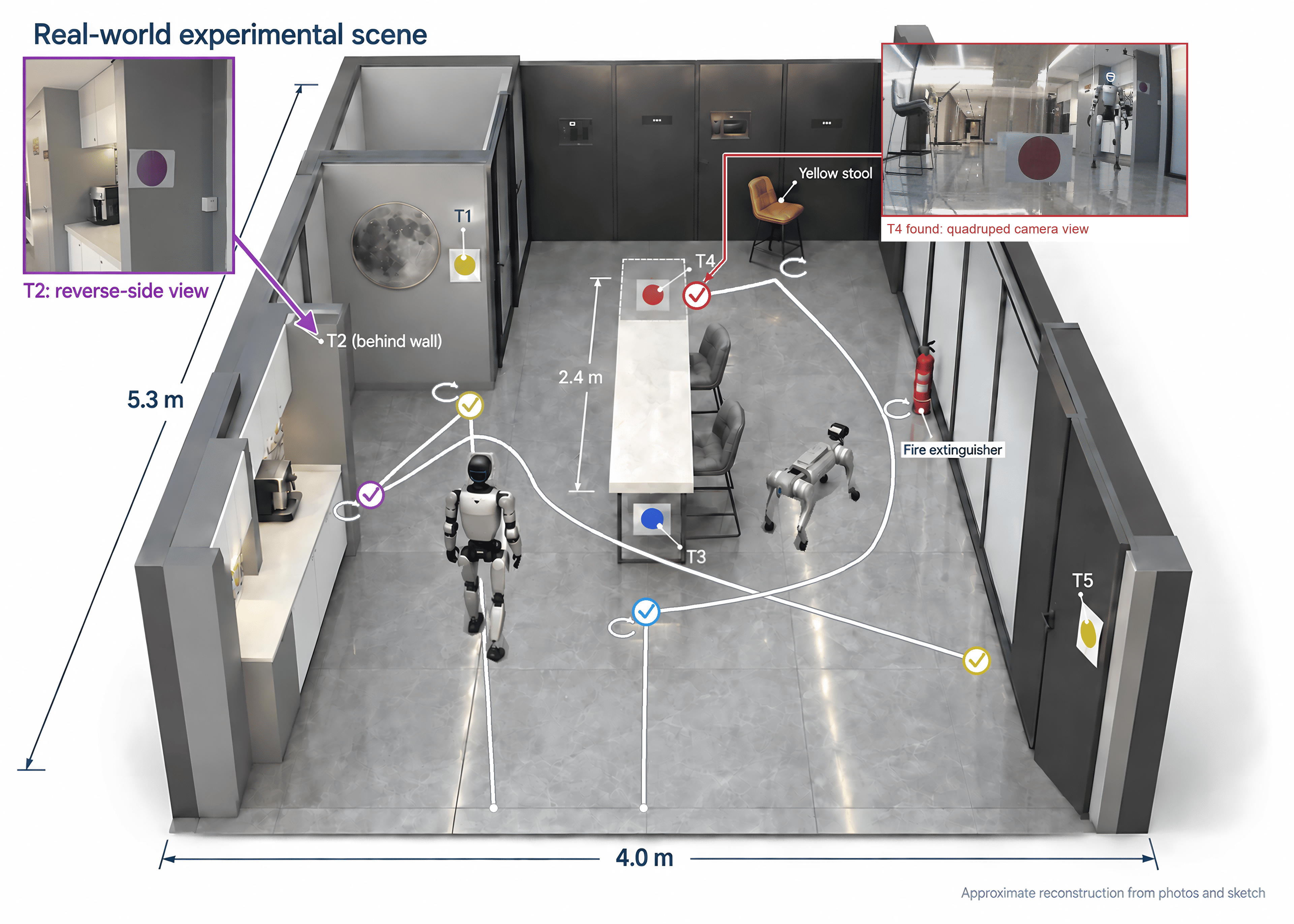}
\caption{Real-world collaborative search with G1 and Go2. The scene is approximately reconstructed from photos and a sketch, showing five targets (T1--T5); the inset shows T2 behind the wall.}
\label{fig:real_world_scene}
\end{figure}

\begin{abstract}
Multi-agent embodied systems can accomplish complex tasks through coordinated perception and action. However, when these systems are deployed on resource-constrained edge devices, small vision-language models (VLMs) must reason over growing interaction histories while handling inter-agent task dependencies and resource conflicts. We propose FRAME, a semi-centralized coordination framework designed for small VLMs. FRAME couples context management with execution scheduling through a shared coordination memory grounded in observations and execution feedback. This design provides compact, agent-specific decision contexts and allows local VLMs to select actions independently while the framework coordinates inter-agent dependencies and resource conflicts. Using Qwen3-VL-4B-Instruct, FRAME achieves higher task completion than the native methods across four simulation benchmarks, increasing task completion from 63.91\% to 90.97\% on MAP-THOR and from 71.25\% to 79.17\% on TDW-MAT. On MAP-THOR, TDW-MAT, and COHERENT, FRAME with a 4B model surpasses both ReAct and the native methods using 32B models in success rate and task completion. In real-world collaborative search, FRAME finds all five targets, compared with three for ReAct, while reducing task time by approximately 9.3\%, lowering the intersection over union of the robots' explored areas from 34.27\% to 16.96\%, and increasing exploration coverage by 23.47 percentage points. These results demonstrate improved coordination performance and execution efficiency with small on-device VLMs, highlighting the potential to reduce reliance on larger models and cloud-based planning for the evaluated tasks. Code is available at \url{https://anonymous.4open.science/r/tdw-mat-04E5}.
\end{abstract}
\begin{figure*}[!t]
    \centering
    \includegraphics[width=\textwidth,height=0.48\textheight,keepaspectratio]{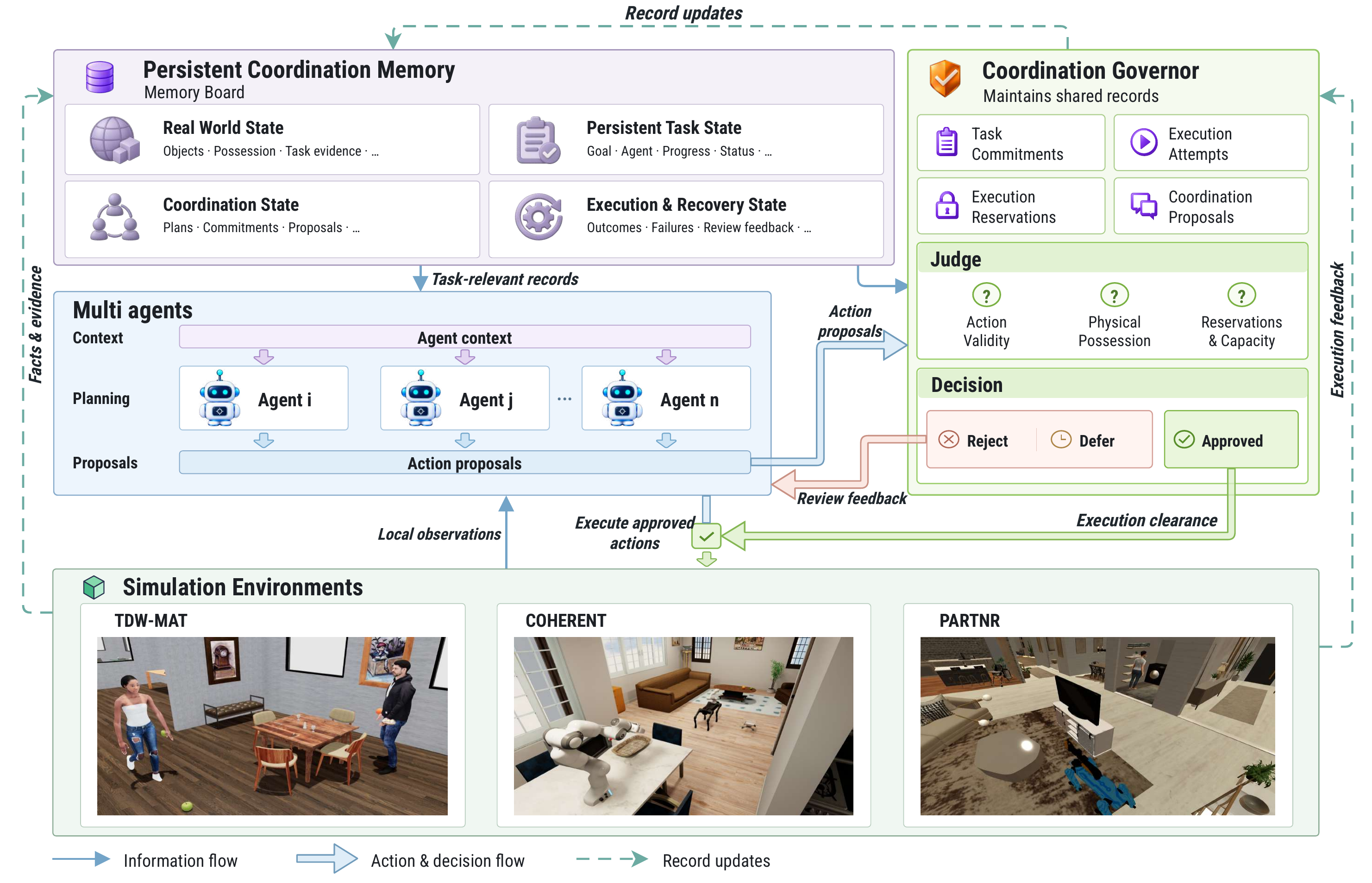}
    \caption{Overview of FRAME. Persistent coordination memory supplies agent-specific dashboards for local planning. The Coordination Governor reviews action proposals against shared state and resource constraints, while environmental observations and execution feedback update the memory.}
    \label{fig:framework-overview}
\end{figure*}

\section{Introduction}
\label{sec:introduction}

Multi-agent embodied systems can accomplish complex tasks by combining complementary observations, spatial coverage, and execution capabilities. Coordinated task allocation and parallel execution allow a team to distribute work and undertake activities that are difficult for a single agent~\cite{Zhao2023RoCoDM}. On-device deployment is relevant when robots have limited or intermittent connectivity to remote inference services, as it reduces dependence on cloud-based planning.
However, the memory and computational constraints of edge devices~\cite{Zhou2019EdgeIP} favor small vision-language models (VLMs), which must support coordination as interaction histories accumulate and agents' actions become interdependent. Effective on-device coordination therefore requires manageable decision contexts and consistent execution across agents.

Existing frameworks provide complementary approaches to embodied coordination. COHERENT and LLaMAR integrate execution feedback into planning, while DART-LLM explicitly represents task dependencies.
Beyond the choice of centralized or decentralized planning, deploying such capabilities with small VLMs raises two closely related challenges. First, agents need compact, up-to-date contexts that retain current facts and task progress without repeatedly processing redundant observations and outdated plans~\cite{Liu2023LostIT, Seo2024REVECAAP}. Second, independently generated requests must respect inter-agent dependencies and resource availability. An agent may rely on a teammate's planned action before it has completed, or compete for an occupied resource. Resolving these interactions must also preserve opportunities for independent work to proceed in parallel.

We propose FRAME, a semi-centralized coordination framework designed for small on-device VLMs. Its key idea is to use the same fact-grounded coordination state for both context management and execution scheduling. A persistent Memory Board maintains environmental facts, task progress, work commitments, and resource states across decision rounds. The framework organizes this information into compact, agent-specific decision views according to information visibility and the current task. Decision views remain fixed during proposal collection. Local VLMs combine these views with their own observations to independently select tasks and actions. This design assigns coordination-state maintenance and context organization to the framework while retaining model-based local decisions.

FRAME connects these decisions to execution through a dynamic request-scheduling mechanism. A Coordination Governor checks proposed actions against shared facts, execution preconditions, and resource occupancy. It uses claims and reservations to arbitrate resource conflicts, advances independent actions in parallel when supported by the environment, and defers conflicting or dependent requests. Ongoing skills can continue while other agents replan. Work commitments, resource claims, and confirmed physical states are recorded separately, so planning can distinguish intended work from execution evidence. Unfinished tasks remain available for subsequent decisions, while observations and execution feedback update the shared memory. This loop links the context used for local planning with the state used for team-level execution coordination.

We evaluate FRAME on MAP-THOR, TDW-MAT, COHERENT, and PARTNR, as well as a real robot system. Using Qwen3-VL-4B-Instruct, FRAME achieves higher task completion than the native methods across all four simulation benchmarks, increasing task completion from 63.91\% to 90.97\% on MAP-THOR and from 71.25\% to 79.17\% on TDW-MAT. On MAP-THOR, TDW-MAT, and COHERENT, FRAME with a 4B model surpasses both ReAct and the native methods using 32B models in success rate and task completion. In real-world collaborative search, FRAME coordinates a Unitree G1 and Go2 with on-device inference to find all five targets, compared with three for ReAct. It also reduces the reported task time by approximately 9.3\%, lowers explored-area intersection over union from 34.27\% to 16.96\%, and increases exploration coverage by 23.47 percentage points, indicating more effective division of exploration effort.

Our main contributions are:
\begin{itemize}
    \item We introduce FRAME, a framework for small on-device VLMs that connects context management and execution scheduling through persistent, fact-grounded coordination state. Agent-specific views provide task-relevant context while the framework maintains shared information across decisions.
    \item We develop a dynamic execution-request scheduling abstraction that preserves local task and action selection while coordinating dependencies, resource conflicts, and concurrent execution. The mechanism distinguishes commitments from confirmed outcomes and updates coordination state using execution feedback.
    \item We evaluate FRAME across four simulation benchmarks, multiple model configurations, and a real robot system, demonstrating improved task performance with a 4B model, superiority over the tested 32B baselines on three benchmarks, and effective on-device collaborative search.
\end{itemize}

\section{Related Work}
\label{sec:related-work}

\subsection{Multi-Agent Embodied Planning and Coordination}

LLM-based multi-robot systems explore task decomposition and assignment~\cite{liu2025coherent,kannan2023smartllm}, modular cooperation and feedback-driven planning~\cite{zhang2024coela,nayak2024llamar}, and capability- or progress-aware coordination~\cite{chen2025emos,liu2025capo}. Programmatic prompting and code generation express robot plans and policies through executable interfaces~\cite{singh2023progprompt,liang2022codeaspolicies}. Symbolic approaches combine language models with PDDL planners~\cite{liu2023llmp,zhang2025lammap}, dependency graphs~\cite{wang2024dartllm}, or temporal-logic constraints~\cite{wu2025selp}; learned predictions also support concurrent planning under uncertainty~\cite{khanal2026multirobot}. Affordance grounding~\cite{ichter2023saycan} and environment-feedback-based replanning~\cite{huang2023innermonologue,skreta2024replan} further connect language-based decisions to physical execution. FRAME focuses on runtime coordination: small on-device VLMs propose actions independently, while shared state supports precondition checks, resource arbitration, and concurrent execution. Work commitments, resource claims, and confirmed outcomes remain distinct.

\subsection{Context Management for On-Device Multi-Agent Systems}

Structured environment representations support planning through scene graphs~\cite{gu2024conceptgraphs,rana2023sayplan,rajvanshi2024saynav} and hierarchical memory retrieval~\cite{xie2024embodiedrag}. Agent memory and subtask records retain planning context~\cite{zhang2024coela,nayak2024llamar}, while hierarchical experience summaries support failure explanation and correction~\cite{liu2023reflect}. Resource-efficient VLM design~\cite{marafioti2025smolvlm} and planner distillation~\cite{ravichandran2025prism} offer complementary model-level approaches to resource-constrained deployment. FRAME instead links runtime context organization with execution scheduling: its Memory Board maintains facts, task progress, commitments, and resource states, supplying compact agent-specific views and the same coordination state to the governor. This coupling targets both context burden and team-level execution consistency.

\section{Method}
\label{sec:method}

\subsection{Problem Formulation and Framework Overview}
\label{sec:method_overview}

Given a natural-language team goal $g$, agents $\mathcal{N}=\{1,\ldots,N\}$ cooperate through their respective perception, reasoning, and execution capabilities. Agent $i$ plans using its local observation $o_i$, available history $h_i$, and skill set $\mathcal{A}_i$. Agents may differ in observation ranges, capabilities, and action durations, requiring coordination of task dependencies and shared resources.

We distinguish the episode-level goal from persistent tasks, which are units of work tracked across coordination rounds, and native actions or skills, which execute that work. The environment adapter defines task granularity. A decision boundary is a point at which an agent can submit a new execution request. Skills may span multiple environment steps, and agents may need to make decisions asynchronously. We use $k$ to index coordination rounds, which may contain both new proposals and requests to continue ongoing execution.

We propose \textbf{FRAME}, a semi-centralized framework for small on-device VLMs. Its \textbf{Persistent Coordination Memory}, referred to as the Memory Board, maintains shared coordination state; the \textbf{Agent-Specific Dashboard} constructs each agent's decision context; and the \textbf{Coordination Governor} checks and schedules execution requests. Agents independently select tasks and actions, while the framework maintains the state and execution constraints needed for team coordination. Algorithm~\ref{alg:interaction_loop} summarizes this process.

\begin{algorithm}[t]
\caption{FRAME Interaction Loop}
\label{alg:interaction_loop}
\small
\algrenewcommand\algorithmicindent{1em}
\begin{algorithmic}[1]
\Require Team goal $g$, agents $\mathcal{N}$, skill sets $\{\mathcal{A}_i\}_{i=1}^{N}$
\State Initialize memory $M$, agent histories, and $k \gets 0$
\While{the episode has not terminated}
    \State Receive observations $O_k$ and execution feedback $F_k$
    \State $M_k \gets \operatorname{Update}(M,O_k,F_k)$
    \ForAll{$i \in \mathcal{N}$}
        \State $D_{i,k} \gets \Phi_i(M_k,o_{i,k},h_{i,k})$
    \EndFor
    \State $P_k \gets \emptyset$
    \ForAll{$i \in \mathcal{N}$}
        \If{agent $i$ is at a decision boundary}
            \State Generate $p_{i,k}$ using Eq.~\eqref{eq:local_proposal}
        \Else
            \State $p_{i,k} \gets \operatorname{Continue}(i)$
        \EndIf
        \State $P_k \gets P_k \cup \{p_{i,k}\}$
    \EndFor
    \State $(U_k,R_k,M_k^{+}) \gets \operatorname{Govern}(M_k,P_k)$
    \State Advance the environment according to $U_k$
    \State Update histories using permitted decisions and available feedback
    \State $M \gets M_k^{+}$; $k \gets k+1$
\EndWhile
\end{algorithmic}
\end{algorithm}

Here, $\operatorname{Continue}(i)$ returns a proposal to continue
agent $i$'s ongoing action under the native executor's rules,
without invoking its local planning module. Coordination feedback $R_k$ is recorded in memory, while new observations and execution outcomes enter the next memory update.

\begin{figure*}[!t]
    \centering
    \includegraphics[width=\textwidth]{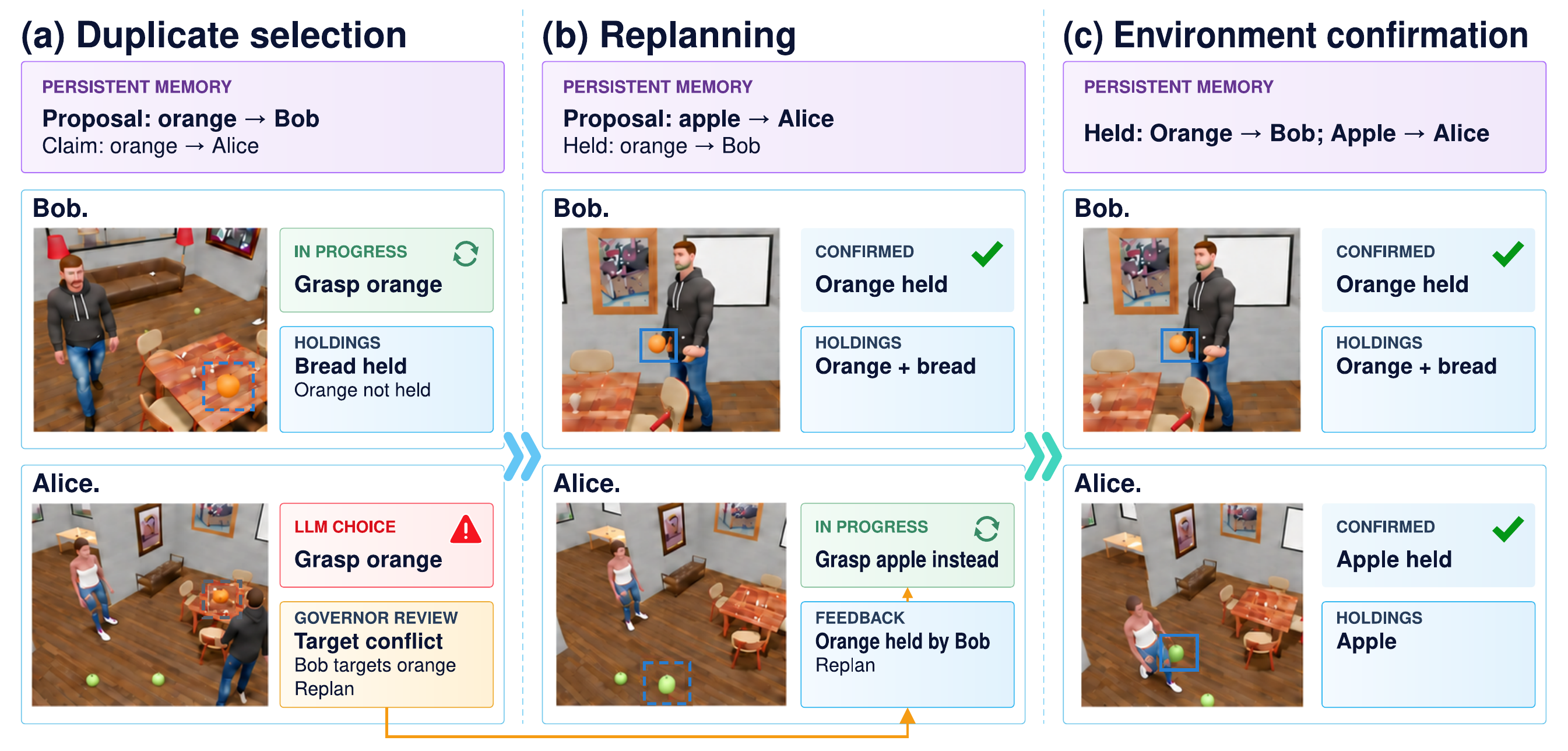}
    \caption{Claim-aware coordination example.
    (a) A conflicting resource claim is detected.
    (b) Alice replans while Bob continues his action.
    (c) Environment feedback confirms possession and releases the corresponding claims.}
    \label{fig:claim-aware-coordination}
\end{figure*}

\subsection{Persistent Coordination Memory}
\label{sec:coordination_memory}

The Memory Board maintains four components throughout an episode:
\begin{equation}
    M_k=(W_k,T_k,C_k,E_k).
    \label{eq:coordination_memory}
\end{equation}
Here, $M_k$ incorporates the observations and execution feedback available at round $k$, while $M_k^{+}$ additionally records that round's coordination decisions.

\textbf{Team World State.}
$W_k$ stores environmental facts permitted by the benchmark, including known objects and regions, physical possession, payloads, task evidence, and remaining execution budgets. Facts are updated from local observations, execution feedback, and permitted environment information. Task evidence may include confirmed deliveries, observed goal relations, or completed skills and exploration activities. Information is disclosed only as permitted by observation and communication protocols.

\textbf{Persistent Task State.}
$T_k$ records each task's goal, assigned agent, progress, and status: pending, in progress, suspended, or completed. Unfinished tasks and their progress are retained when agents switch tasks, allowing later planning to reconsider them. Completion follows the task's tracking granularity; completing a skill-level task does not necessarily achieve the team goal.

\textbf{Coordination State.}
$C_k$ records each agent's current plan, associated task, and public work commitment. It also maintains object claims and, where applicable, exploration-region reservations to coordinate resource use and reduce redundant work. Claims express commitments to use resources and are recorded separately from physical possession.

\textbf{Execution and Recovery State.}
$E_k$ records execution outcomes, failures, coordination events, and review feedback, associating execution evidence with the corresponding agent and task or action. It also tracks repeated actions and lack of progress. These records support feedback, temporary action restrictions, and recovery rules using environment-specific progress criteria.

\subsection{Agent-Specific Dashboard}
\label{sec:agent_dashboard}

For agent $i$ at round $k$, the dashboard is constructed as
\begin{equation}
    D_{i,k}=\Phi_i(M_k,o_{i,k},h_{i,k}),
    \label{eq:agent_dashboard}
\end{equation}
where $\Phi_i$ selects and organizes information according to agent identity, information visibility, and the current task. The view may consist of shared cards, local world descriptions, and history summaries. All views are constructed from the same memory snapshot before proposal collection, preventing unpublished proposals from entering later agents' coordination views through planner invocation order.

\textbf{Decision context.} Self state describes the agent's position, payload, controlled resources, and current task commitment. Peer state presents teammates' public commitments, resource possession, and valid claims. Team progress summarizes permitted task evidence, unfinished work, and available execution budgets.

\textbf{History and planning support.} Coordination context includes recent commitment and claim changes, review feedback, supported communication records, and available failure or lack-of-progress information. History windows, summaries, or structured entries limit context length while retaining relevant information. Planning support provides available actions and parameter ranges based on local observations, physical possession, and agent capabilities through candidate menus, tool interfaces, or constrained parameter representations.

At a decision boundary, agent $i$ generates
\begin{equation}
    p_{i,k}
    =\operatorname{Plan}_i
    \left(g,o_{i,k},h_{i,k},D_{i,k},\mathcal{A}_i\right),
    \label{eq:local_proposal}
\end{equation}
where $\operatorname{Plan}_i$ denotes its local planning module and $h_{i,k}$ is the history available for planning at round $k$. Planning support is supplied alongside the dashboard. The proposal may continue the current task, advance another task, explore, wait, or use a communication operation supported by the environment.

\subsection{Coordination Governor}
\label{sec:coordination_governor}

\begin{table*}[!t]
\centering
\caption{Performance of FRAME and baselines across four simulation benchmarks (\%; higher is better). Native denotes the native method for each benchmark. Bold and underlining indicate the best and second-best scores in each column, respectively.}
\label{tab:main_results}
\footnotesize
\setlength{\tabcolsep}{3pt}
\renewcommand{\arraystretch}{1.1}
\begin{tabular*}{\textwidth}{@{\extracolsep{\fill}}llrrrrrrrr@{}}
\toprule
& & \multicolumn{2}{c}{TDW-MAT} & \multicolumn{2}{c}{COHERENT}
& \multicolumn{2}{c}{PARTNR} & \multicolumn{2}{c}{MAP-THOR} \\
\cmidrule(lr){3-4}\cmidrule(lr){5-6}\cmidrule(lr){7-8}\cmidrule(lr){9-10}
Model & Method & SR & TR & SR & GCR & SR & GCR & SR & TR \\
\midrule
GPT-5.5 & Native
& \textbf{58.33} & \textbf{93.33} & \textbf{100.00} & \textbf{100.00}
& \textbf{65.45} & \textbf{82.11} & \textbf{73.60} & \textbf{96.03} \\
\midrule
\multicolumn{1}{c}{\multirow{3}{*}{Qwen3-VL-4B-Instruct}} & Native
& 4.17 & 71.25 & 10.00 & 27.27 & 26.79 & 48.02 & 22.40 & 63.91 \\
& ReAct
& 8.33 & 72.08 & 20.00 & 35.06 & 26.79 & 48.02 & 46.40 & 78.46 \\
& \textbf{Ours}
& \underline{16.67} & \underline{79.17} & \underline{72.50} & \underline{84.42}
& \underline{44.64} & \underline{63.15} & \underline{69.60} & \underline{90.97} \\
\bottomrule
\end{tabular*}
\end{table*}

The governor processes the request set $P_k=\{p_{i,k}\}_{i\in\mathcal{N}}$ as
\begin{equation}
    (U_k,R_k,M_k^{+})
    =\operatorname{Govern}(M_k,P_k),
    \label{eq:coordination_governor}
\end{equation}
where $U_k$ is the execution schedule, $R_k$ is coordination feedback, and $M_k^{+}$ is the updated memory. Each request identifies the agent, native action and parameters, associated task, and relevant resources, and distinguishes a new decision from a continuation of ongoing execution.

\textbf{Validation and arbitration.}
The governor checks execution preconditions, resource claims, physical possession, and ongoing actions using permitted benchmark state, execution feedback, and adapter-specific constraints. Conflicts among requests in the same round are resolved jointly. When agents request the same exclusive resource, the configured arbitration rule determines which requests may proceed. Resources include objects, containers, and, where applicable, reserved exploration regions.

\textbf{Scheduling and task commitments.}
Validated requests are started, continued, or deferred according to native execution rules. Independent actions can advance in parallel when supported by the environment, while validation alone does not imply immediate execution. The governor updates task responsibilities and work status in $T_k$ according to its decisions. Continuing a task retains the existing commitment; when a task switch takes effect, the previous unfinished task is suspended and the new commitment is recorded. Switching away from an ongoing skill follows the native executor's termination or cancellation mechanism.

\textbf{Resource updates and execution evidence.}
Claims are updated or released as tasks, execution states, resource ownership, or claim validity change. Physical possession, action outcomes, and task progress are updated from permitted state information or execution feedback. This distinction helps prevent the LLM from confusing task release with putting down an object. The memory $M_k^{+}$ records coordination decisions and commitment or claim changes; physical execution outcomes are recorded when environment feedback arrives. Coordination feedback and execution records enter subsequent dashboards according to visibility and context-organization rules.

Figure~\ref{fig:claim-aware-coordination} illustrates this distinction in TDW-MAT. A conflicting claim prompts Alice to replan while Bob continues his action. Subsequent environment feedback confirms possession and updates the corresponding claims.

\section{Experiments}
\label{sec:experiments}

We conduct the following experiments and analyses to evaluate FRAME's on-device performance and explore the feasibility of on-device deployment in real-world multi-agent embodied tasks.

\subsection{Simulation Benchmark Evaluation}

To assess FRAME's on-device capability, we compare FRAME, ReAct~\cite{yao2023react}, and native methods using Qwen3-VL-4B-Instruct~\cite{Bai2025Qwen3VLTR} on the homogeneous-agent transport benchmarks MAP-THOR and TDW-MAT and the heterogeneous-agent benchmarks PARTNR~\cite{chang2025partnr} and COHERENT. We also evaluate each benchmark's native method with GPT-5.5 for comparison.

Following each benchmark's native evaluation protocol, we report success rate (SR), transport rate (TR), and goal completion rate (GCR), as applicable.

As shown in Table~\ref{tab:main_results}, FRAME outperforms both ReAct and the native methods in overall SR and completion metrics across all four benchmarks when using the same Qwen3-VL-4B-Instruct model. Relative to the stronger small-model baseline on each benchmark, FRAME improves TR by 12.51 percentage points on MAP-THOR and 7.09 points on TDW-MAT, and GCR by 15.13 points on PARTNR and 49.36 points on COHERENT.

Beyond the same-model comparisons, FRAME with a 4B model achieves completion scores closer to those of the GPT-5.5-based native methods than either small-model baseline across all four benchmarks.

\begin{figure*}[!t]
\centering
\includegraphics[width=\textwidth]{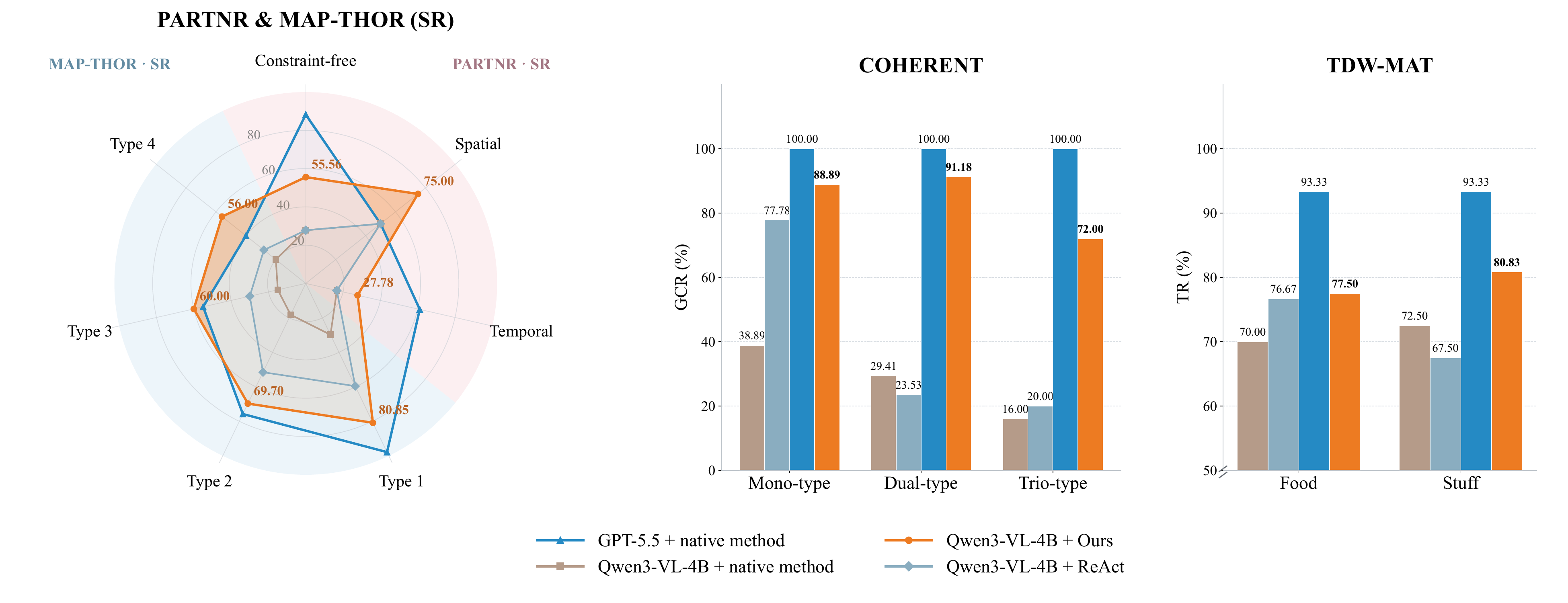}
\caption{Task-category performance across four simulation benchmarks. The radar plot shows SR for the displayed PARTNR and MAP-THOR categories; the bar charts show TR for TDW-MAT and GCR for COHERENT. FRAME (Ours), ReAct, and native methods use Qwen3-VL-4B-Instruct, with GPT-5.5 native methods included for comparison. All scores are percentages.}
\label{fig:simulation_categories}
\end{figure*}

Figure~\ref{fig:simulation_categories} complements the overall results with a task-category breakdown, showing SR for PARTNR and MAP-THOR, TR for TDW-MAT, and GCR for COHERENT. FRAME outperforms both small-model baselines in each category shown. On PARTNR's spatial tasks, FRAME also exceeds the GPT-5.5 native method in SR (75.00\% versus 50.00\%). On MAP-THOR, it achieves higher SR on Type~3 (60.00\% versus 55.00\%) and Type~4 (56.00\% versus 40.00\%) tasks. For TDW-MAT and COHERENT, FRAME improves over both small-model baselines in every displayed category but remains below the GPT-5.5 native methods in TR and GCR, respectively.

These results demonstrate FRAME's advantage over the tested frameworks with the same small model and its potential for on-device multi-agent applications.

\subsection{Real-World Experiments}

\afterpage{%
\begin{figure*}[!t]
\centering
\includegraphics[width=\textwidth]{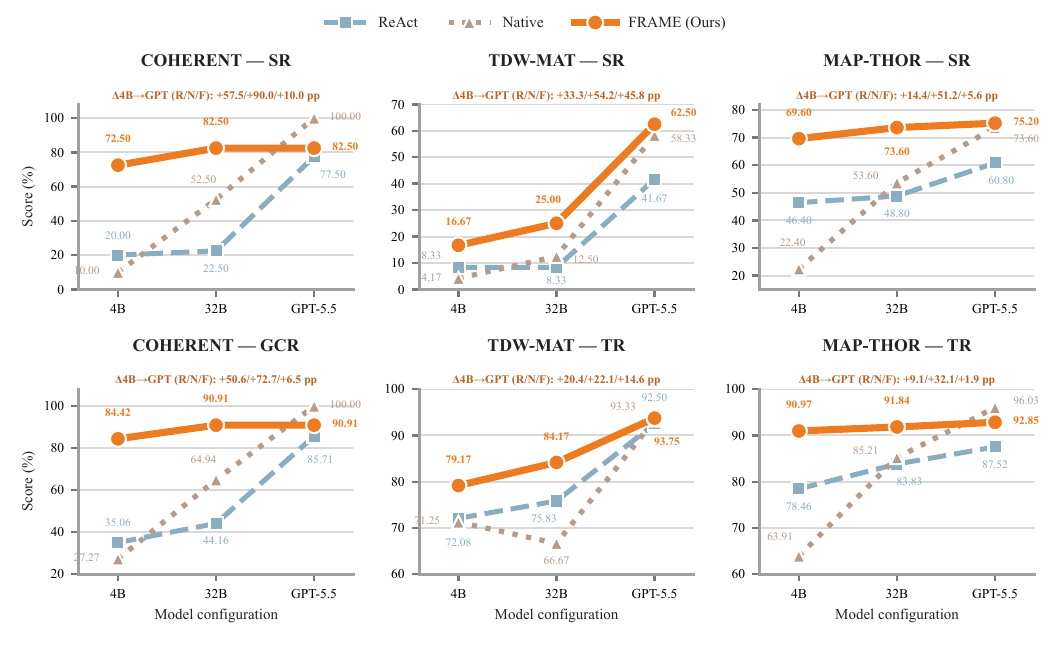}
\caption{Model-scale comparison: Annotations show gains from 4B to GPT-5.5 in percentage points; R/N/F denote ReAct, Native, and FRAME. Smaller gains suggest lower sensitivity to model scale. The 4B/32B configurations are Qwen3-VL-4B-Instruct/Qwen3-VL-32B-Instruct on all three benchmarks. Native denotes PEFA on COHERENT, CoELA on TDW-MAT, and LLaMAR on MAP-THOR.}
\label{fig:model_scale}
\end{figure*}
}

To further evaluate FRAME in real-world tasks, we deploy a heterogeneous team comprising a Unitree Go2 and a Unitree G1 in the office environment shown in Figure~\ref{fig:real_world_scene}. The robots must cooperate to find five targets that are not all visible from their starting positions. The targets are placed at different heights, making it difficult for either robot alone to locate all five effectively and requiring complementary sensing and coordinated exploration. 

We compare FRAME and ReAct, both using Qwen3-VL-4B-Instruct deployed on-device, with a human baseline in terms of targets found, execution time, robot path length, exploration coverage, and exploration overlap measured by intersection over union (IoU).

\begin{table}[!htb]
\centering
\caption{Real-world collaborative search. Bold and underlining mark the best and second-best distinct values in each row, respectively, following the arrows and excluding path lengths. Coverage and IoU use trajectory neighborhoods of radius 0.5~m.}
\label{tab:real_world}
\begin{tabular*}{\columnwidth}{@{\extracolsep{\fill}}lrrr@{}}
\toprule
Metric & FRAME & ReAct & Human \\
\midrule
Targets found $\uparrow$ & \textbf{5/5} & \underline{3/5} & \textbf{5/5} \\
Time (s) $\downarrow$ & \underline{833.83} & 919.69 & \textbf{417.53} \\
G1 path (m) & 10.34 & 20.81 & 23.50 \\
Go2 path (m) & 11.15 & 6.06 & 18.01 \\
Coverage (\%) $\uparrow$ & \underline{64.22} & 40.75 & \textbf{67.65} \\
IoU (\%) $\downarrow$ & \underline{16.96} & 34.27 & \textbf{14.40} \\
\bottomrule
\end{tabular*}
\end{table}

As shown in Table~\ref{tab:real_world}, FRAME outperforms ReAct in both target discovery and exploration efficiency. It finds all five targets, compared with three for ReAct, while reducing execution time by approximately 9.3\% and total travel distance by 20.0\%. Exploration coverage increases from 40.75\% to 64.22\%, while IoU decreases from 34.27\% to 16.96\%, indicating broader coverage with less redundant exploration. Compared with the human baseline, FRAME finds the same number of targets and achieves similar coverage and IoU, although it requires substantially more time. 

Together, these results suggest that FRAME can effectively coordinate complementary robots using a small on-device model.

\subsection{Model Scale and Task Performance}

To assess the gains from model upgrades and FRAME's support for small on-device models, we compare FRAME, ReAct, and the native methods on COHERENT, TDW-MAT, and MAP-THOR using Qwen3-VL-4B, Qwen3-VL-32B-Instruct, and GPT-5.5.

Figure~\ref{fig:model_scale} shows success rate (SR) and the task completion metric (TR), following each benchmark's definitions.

FRAME achieves strong task performance with a small model suitable for on-device deployment. Across all three benchmarks, FRAME with 4B outperforms both baselines with 32B in SR and task completion. On MAP-THOR, it achieves 69.60\% SR and 90.97\% TR, exceeding the strongest 32B baseline, LLaMAR, at 53.60\% and 85.21\%, respectively. On TDW-MAT, it achieves 16.67\% SR and 79.17\% TR, surpassing both 32B baselines. On COHERENT, it reaches 72.50\% SR and 84.42\% GCR, compared with 52.50\% and 64.94\% for the strongest 32B baseline. 

Moreover, its TR on MAP-THOR and GCR on COHERENT reach 94.7\% and 84.4\% of the corresponding native methods' scores with GPT-5.5. These results suggest that FRAME can partially compensate for model-capability limitations, narrowing the task-performance gap between small-model and large-model systems.

FRAME improves from 4B to 32B on all three benchmarks, while further gains with GPT-5.5 vary by benchmark. From 4B to GPT-5.5, FRAME's GCR on COHERENT increases by 6.49 percentage points, compared with 50.65 for ReAct and 72.73 for the native method. On MAP-THOR, the corresponding TR gains are 1.88, 9.06, and 32.12 points; on TDW-MAT, they are 14.58, 20.42, and 22.08 points. Across these benchmarks, FRAME shows smaller 4B-to-GPT-5.5 gains in completion metrics than either baseline.

We hypothesize that ReAct and the native methods rely more heavily on the underlying model's context management and reasoning from first-person observations. FRAME's structured memory, agent-specific context, and explicit execution coordination may reduce these demands, enabling small models to perform effectively.

\subsection{Cross-Model Assignment on Heterogeneous Agents}

\begin{table}[!htb]
\centering
\caption{Comparison of two model-agent assignments on PARTNR.}
\label{tab:cross_model_assignment}
\footnotesize
\setlength{\tabcolsep}{2pt}
\begin{tabular*}{\columnwidth}{@{\extracolsep{\fill}}lrr@{}}
\toprule
Metric & \shortstack[c]{GPT-5.5 human\\+ Qwen3VL-4b robot} & \shortstack[c]{Qwen3VL-4b human\\+ GPT-5.5 robot} \\
\midrule
SR (\%) $\uparrow$ & \textbf{55.36} & \textbf{55.36} \\
Mean PC (\%) $\uparrow$ & 73.49 & \textbf{76.81} \\
Mean time (s) $\downarrow$ & 590.50 & \textbf{433.53} \\
Tokens per task $\downarrow$ & \textbf{80,278} & 116,424 \\
Mean replans (H/R) & 6.70 / 14.11 & 19.02 / 10.11 \\
Action failure (\%, H/R) $\downarrow$ & 41.81 / 58.18 & 67.42 / 35.90 \\
\bottomrule
\end{tabular*}
\end{table}

To investigate how to use FRAME more effectively, we evaluate two model-agent assignments within the framework on the same 56 PARTNR tasks, swapping GPT-5.5 and Qwen3-VL-4B between the simulated human and robot agents.

As shown in Table~\ref{tab:cross_model_assignment}, both assignments achieve an SR of 55.36\%, supporting FRAME's compatibility with the tested models in either role. The assignment primarily affects execution efficiency and resource usage. Assigning GPT-5.5 to the robot rather than the human increases mean percent complete (PC) by 3.32 percentage points and reduces mean runtime by 26.58\%, but increases token usage by 45.03\%. Across the two configurations, GPT-5.5 is associated with fewer replanning events and a lower proportion of action tickets terminating in failure in each role.

These results indicate a task-dependent allocation trade-off. Assigning GPT-5.5 to the human role and Qwen3-VL-4B to the robot favors lower token usage, whereas the reverse assignment favors higher completion and shorter runtime.
\section{Conclusion}
\label{sec:conclusion}

We presented FRAME, a semi-centralized multi-agent coordination framework for small on-device VLMs. Through Persistent Coordination Memory, Agent-Specific Dashboards, and a Coordination Governor, FRAME unifies context management and execution scheduling in a shared-fact-driven loop, reducing coordination burden while preserving local autonomy. Results on four simulation benchmarks show that FRAME improves small-model task performance across different task structures and agent configurations. Model comparisons on MAP-THOR further demonstrate that the framework narrows the task-performance gap between small and large models. In real-world experiments, FRAME with an on-device small model reduces redundant exploration and finds more targets in less time, improving both division of labor and execution efficiency. These results offer a practical system design for multi-agent embodied coordination under resource constraints.

\section*{Acknowledgments}
The authors used Codex to generate Figure~\ref{fig:real_world_scene} from photographs of the
real-world scene and to translate the main text into English and
correct grammatical errors.

\AddToHookNext{env/thebibliography/begin}{\linespread{0.96}\selectfont}


\begin{thebibliography}{10}
\providecommand{\url}[1]{#1}
\csname url@rmstyle\endcsname
\providecommand{\newblock}{\relax}
\providecommand{\bibinfo}[2]{#2}
\providecommand\BIBentrySTDinterwordspacing{\spaceskip=0pt\relax}
\providecommand\BIBentryALTinterwordstretchfactor{4}
\providecommand\BIBentryALTinterwordspacing{\spaceskip=\fontdimen2\font plus
\BIBentryALTinterwordstretchfactor\fontdimen3\font minus
  \fontdimen4\font\relax}
\providecommand\BIBforeignlanguage[2]{{%
\expandafter\ifx\csname l@#1\endcsname\relax
\typeout{** WARNING: IEEEtran.bst: No hyphenation pattern has been}%
\typeout{** loaded for the language `#1'. Using the pattern for}%
\typeout{** the default language instead.}%
\else
\language=\csname l@#1\endcsname
\fi
#2}}

\bibitem{Zhao2023RoCoDM}
\BIBentryALTinterwordspacing
M.-D. Zhao, S.~Jain, and S.~Song, ``Roco: Dialectic multi-robot collaboration
  with large language models,'' \emph{2024 IEEE International Conference on
  Robotics and Automation (ICRA)}, pp. 286--299, 2023. [Online]. Available:
  \url{https://api.semanticscholar.org/CorpusID:259501567}
\BIBentrySTDinterwordspacing

\bibitem{Zhou2019EdgeIP}
\BIBentryALTinterwordspacing
Z.~Zhou, X.~Chen, E.~Li, L.~Zeng, K.~Luo, and J.~Zhang, ``Edge intelligence:
  Paving the last mile of artificial intelligence with edge computing,''
  \emph{Proceedings of the IEEE}, vol. 107, pp. 1738--1762, 2019. [Online].
  Available: \url{https://api.semanticscholar.org/CorpusID:165163986}
\BIBentrySTDinterwordspacing

\bibitem{Liu2023LostIT}
\BIBentryALTinterwordspacing
N.~F. Liu, K.~Lin, J.~Hewitt, A.~Paranjape, M.~Bevilacqua, F.~Petroni, and
  P.~Liang, ``Lost in the middle: How language models use long contexts,''
  \emph{Transactions of the Association for Computational Linguistics},
  vol.~12, pp. 157--173, 2023. [Online]. Available:
  \url{https://api.semanticscholar.org/CorpusID:259360665}
\BIBentrySTDinterwordspacing

\bibitem{Seo2024REVECAAP}
\BIBentryALTinterwordspacing
S.~hun Seo, S.~Noh, J.~Lee, S.~Lim, W.~H. Lee, and H.~S. Kang, ``Reveca:
  Adaptive planning and trajectory-based validation in cooperative language
  agents using information relevance and relative proximity,'' 2024. [Online].
  Available: \url{https://api.semanticscholar.org/CorpusID:277820623}
\BIBentrySTDinterwordspacing

\bibitem{liu2025coherent}
\BIBentryALTinterwordspacing
K.~Liu, Z.~Tang, D.~Wang, Z.~Wang, X.~Li, and B.~Zhao, ``{COHERENT}:
  Collaboration of heterogeneous multi-robot system with large language
  models,'' in \emph{2025 IEEE International Conference on Robotics and
  Automation (ICRA)}, 2025. [Online]. Available:
  \url{https://arxiv.org/abs/2409.15146}
\BIBentrySTDinterwordspacing

\bibitem{kannan2023smartllm}
S.~S. Kannan, V.~L.~N. Venkatesh, and B.-C. Min, ``{SMART-LLM}: Smart
  multi-agent robot task planning using large language models,'' \emph{arXiv
  preprint arXiv:2309.10062}, 2023.

\bibitem{zhang2024coela}
\BIBentryALTinterwordspacing
H.~Zhang, W.~Du, J.~Shan, Q.~Zhou, Y.~Du, J.~B. Tenenbaum, T.~Shu, and C.~Gan,
  ``Building cooperative embodied agents modularly with large language
  models,'' in \emph{The Twelfth International Conference on Learning
  Representations}, 2024. [Online]. Available:
  \url{https://openreview.net/forum?id=EnXJfQqy0K}
\BIBentrySTDinterwordspacing

\bibitem{nayak2024llamar}
\BIBentryALTinterwordspacing
S.~Nayak, A.~M. Orozco, M.~{Ten Have}, \emph{et~al.}, ``Long-horizon planning
  for multi-agent robots in partially observable environments,'' in
  \emph{Advances in Neural Information Processing Systems}, vol.~37, 2024.
  [Online]. Available:
  \url{https://proceedings.neurips.cc/paper_files/paper/2024/hash/7d6e85e88495104442af94c98e899659-Abstract-Conference.html}
\BIBentrySTDinterwordspacing

\bibitem{chen2025emos}
\BIBentryALTinterwordspacing
J.~Chen, C.~Yu, X.~Zhou, T.~Xu, Y.~Mu, M.~Hu, W.~Shao, Y.~Wang, G.~Li, and
  L.~Shao, ``{EMOS}: Embodiment-aware heterogeneous multi-robot operating
  system with {LLM} agents,'' in \emph{The Thirteenth International Conference
  on Learning Representations}, 2025. [Online]. Available:
  \url{https://proceedings.iclr.cc/paper_files/paper/2025/hash/8ec46cecdae5407662899c5f6698cd8b-Abstract-Conference.html}
\BIBentrySTDinterwordspacing

\bibitem{liu2025capo}
\BIBentryALTinterwordspacing
J.~Liu, P.~Zhou, Y.~Du, A.-H. Tan, C.~G. Snoek, J.-J. Sonke, and E.~Gavves,
  ``{CaPo}: Cooperative plan optimization for efficient embodied multi-agent
  cooperation,'' in \emph{The Thirteenth International Conference on Learning
  Representations}, 2025. [Online]. Available:
  \url{https://proceedings.iclr.cc/paper_files/paper/2025/hash/b07091c16719ad3990e3d1ccee6641f1-Abstract-Conference.html}
\BIBentrySTDinterwordspacing

\bibitem{singh2023progprompt}
I.~Singh, V.~Blukis, A.~Mousavian, \emph{et~al.}, ``{ProgPrompt}: Generating
  situated robot task plans using large language models,'' in \emph{Proc. IEEE
  Int. Conf. Robot. Autom. (ICRA)}, 2023.

\bibitem{liang2022codeaspolicies}
J.~Liang, W.~Huang, F.~Xia, \emph{et~al.}, ``Code as policies: Language model
  programs for embodied control,'' \emph{arXiv preprint arXiv:2209.07753},
  2022.

\bibitem{liu2023llmp}
B.~Liu, Y.~Jiang, X.~Zhang, \emph{et~al.}, ``{LLM+P}: Empowering large language
  models with optimal planning proficiency,'' \emph{arXiv preprint
  arXiv:2304.11477}, 2023.

\bibitem{zhang2025lammap}
\BIBentryALTinterwordspacing
X.~Zhang, H.~Qin, F.~Wang, Y.~Dong, and J.~Li, ``{LaMMA-P}: Generalizable
  multi-agent long-horizon task allocation and planning with {LM}-driven {PDDL}
  planner,'' in \emph{2025 IEEE International Conference on Robotics and
  Automation (ICRA)}, 2025. [Online]. Available:
  \url{https://arxiv.org/abs/2409.20560}
\BIBentrySTDinterwordspacing

\bibitem{wang2024dartllm}
\BIBentryALTinterwordspacing
Y.~Wang, R.~Xiao, J.~Y. {Louhi Kasahara}, R.~Yajima, K.~Nagatani, A.~Yamashita,
  and H.~Asama, ``{DART-LLM}: Dependency-aware multi-robot task decomposition
  and execution using large language models,'' \emph{arXiv preprint
  arXiv:2411.09022}, 2024. [Online]. Available:
  \url{https://arxiv.org/abs/2411.09022}
\BIBentrySTDinterwordspacing

\bibitem{wu2025selp}
\BIBentryALTinterwordspacing
Y.~Wu, Z.~Xiong, Y.~Hu, S.~S. Iyengar, N.~Jiang, A.~Bera, L.~Tan, and
  S.~Jagannathan, ``{SELP}: Generating safe and efficient task plans for robot
  agents with large language models,'' in \emph{2025 IEEE International
  Conference on Robotics and Automation (ICRA)}, 2025. [Online]. Available:
  \url{https://arxiv.org/abs/2409.19471}
\BIBentrySTDinterwordspacing

\bibitem{khanal2026multirobot}
\BIBentryALTinterwordspacing
A.~Khanal, A.~Paudel, H.~Pham, and G.~J. Stein, ``Multi-robot learning-informed
  task planning under uncertainty,'' in \emph{2026 IEEE International
  Conference on Robotics and Automation (ICRA)}, 2026. [Online]. Available:
  \url{https://arxiv.org/abs/2603.20544}
\BIBentrySTDinterwordspacing

\bibitem{ichter2023saycan}
B.~Ichter, A.~Brohan, Y.~Chebotar, \emph{et~al.}, ``Do as i can, not as i say:
  Grounding language in robotic affordances,'' in \emph{Proc. Conf. Robot
  Learn. (CoRL)}, vol. 205, 2023, pp. 287--318.

\bibitem{huang2023innermonologue}
W.~Huang, F.~Xia, T.~Xiao, \emph{et~al.}, ``Inner monologue: Embodied reasoning
  through planning with language models,'' in \emph{Proc. Conf. Robot Learn.
  (CoRL)}, vol. 205, 2023, pp. 1769--1782.

\bibitem{skreta2024replan}
M.~Skreta, Z.~Zhou, J.~L. Yuan, \emph{et~al.}, ``{RePLan}: Robotic replanning
  with perception and language models,'' \emph{arXiv preprint
  arXiv:2401.04157}, 2024.

\bibitem{gu2024conceptgraphs}
\BIBentryALTinterwordspacing
Q.~Gu, A.~Kuwajerwala, S.~Morin, K.~M. Jatavallabhula, B.~Sen, A.~Agarwal,
  C.~Rivera, W.~Paul, K.~Ellis, R.~Chellappa, C.~Gan, C.~M. de~Melo, J.~B.
  Tenenbaum, A.~Torralba, F.~Shkurti, and L.~Paull, ``{ConceptGraphs}:
  Open-vocabulary {3D} scene graphs for perception and planning,'' in
  \emph{2024 IEEE International Conference on Robotics and Automation (ICRA)},
  2024, pp. 5021--5028. [Online]. Available:
  \url{https://arxiv.org/abs/2309.16650}
\BIBentrySTDinterwordspacing

\bibitem{rana2023sayplan}
\BIBentryALTinterwordspacing
K.~Rana, J.~Haviland, S.~Garg, J.~Abou-Chakra, I.~Reid, and N.~Suenderhauf,
  ``{SayPlan}: Grounding large language models using {3D} scene graphs for
  scalable robot task planning,'' in \emph{Proceedings of The 7th Conference on
  Robot Learning}, ser. Proceedings of Machine Learning Research, vol.
  229.\hskip 1em plus 0.5em minus 0.4em\relax PMLR, 2023, pp. 23--72. [Online].
  Available: \url{https://proceedings.mlr.press/v229/rana23a.html}
\BIBentrySTDinterwordspacing

\bibitem{rajvanshi2024saynav}
A.~Rajvanshi, K.~Sikka, X.~Lin, \emph{et~al.}, ``{SayNav}: Grounding large
  language models for dynamic planning to navigation in new environments,'' in
  \emph{Proc. Int. Conf. Autom. Plan. Sched. (ICAPS)}, vol.~34, 2024, pp.
  464--474.

\bibitem{xie2024embodiedrag}
\BIBentryALTinterwordspacing
Q.~Xie, S.~Y. Min, P.~Ji, Y.~Yang, T.~Zhang, K.~Xu, A.~Bajaj, R.~Salakhutdinov,
  M.~Johnson-Roberson, and Y.~Bisk, ``{Embodied-RAG}: General non-parametric
  embodied memory for retrieval and generation,'' \emph{arXiv preprint
  arXiv:2409.18313}, 2024. [Online]. Available:
  \url{https://arxiv.org/abs/2409.18313}
\BIBentrySTDinterwordspacing

\bibitem{liu2023reflect}
Z.~Liu, A.~Bahety, and S.~Song, ``{REFLECT}: Summarizing robot experiences for
  failure explanation and correction,'' in \emph{Proc. Conf. Robot Learn.
  (CoRL)}, vol. 229, 2023, pp. 3468--3484.

\bibitem{marafioti2025smolvlm}
A.~Marafioti, O.~Zohar, M.~Farr{\'e}, \emph{et~al.}, ``{SmolVLM}: Redefining
  small and efficient multimodal models,'' \emph{arXiv preprint
  arXiv:2504.05299}, 2025.

\bibitem{ravichandran2025prism}
\BIBentryALTinterwordspacing
Z.~Ravichandran, I.~Hounie, F.~Cladera, A.~Ribeiro, G.~J. Pappas, and V.~Kumar,
  ``Distilling on-device language models for robot planning with minimal human
  intervention,'' in \emph{Proceedings of The 9th Conference on Robot
  Learning}, ser. Proceedings of Machine Learning Research, vol. 305.\hskip 1em
  plus 0.5em minus 0.4em\relax PMLR, 2025, pp. 4859--4884. [Online]. Available:
  \url{https://proceedings.mlr.press/v305/ravichandran25a.html}
\BIBentrySTDinterwordspacing

\bibitem{yao2023react}
\BIBentryALTinterwordspacing
S.~Yao, J.~Zhao, D.~Yu, N.~Du, I.~Shafran, K.~Narasimhan, and Y.~Cao,
  ``{ReAct}: Synergizing reasoning and acting in language models,'' in
  \emph{The Eleventh International Conference on Learning Representations},
  2023. [Online]. Available: \url{https://openreview.net/forum?id=WE_vluYUL-X}
\BIBentrySTDinterwordspacing

\bibitem{Bai2025Qwen3VLTR}
\BIBentryALTinterwordspacing
S.~Bai, Y.~Cai, R.-Z. Chen, \emph{et~al.}, ``Qwen3-vl technical report,''
  \emph{ArXiv}, vol. abs/2511.21631, 2025. [Online]. Available:
  \url{https://api.semanticscholar.org/CorpusID:283262018}
\BIBentrySTDinterwordspacing

\bibitem{chang2025partnr}
\BIBentryALTinterwordspacing
M.~Chang, G.~Chhablani, A.~Clegg, M.~D. Cote, R.~Desai, M.~Hlavac,
  V.~Karashchuk, J.~Krantz, R.~Mottaghi, P.~Parashar, S.~Patki, I.~Prasad,
  X.~Puig, A.~Rai, R.~Ramrakhya, D.~Tran, J.~Truong, J.~Turner, E.~Undersander,
  and T.-Y. Yang, ``{PARTNR}: A benchmark for planning and reasoning in
  embodied multi-agent tasks,'' in \emph{The Thirteenth International
  Conference on Learning Representations}, 2025. [Online]. Available:
  \url{https://proceedings.iclr.cc/paper_files/paper/2025/hash/a3cf318fbeec1126da21e9185ae9908c-Abstract-Conference.html}
\BIBentrySTDinterwordspacing

\end{thebibliography}
\end{document}